\def\arxivversion{1}
\documentclass[11pt]{article}
\ifdefined\arxivversion
\usepackage[preprint]{acl}
\else
\usepackage[review]{acl}
\fi
\usepackage{times}
\usepackage{latexsym}
\usepackage[T1]{fontenc}
\usepackage[utf8]{inputenc}
\usepackage{microtype}
\usepackage{inconsolata}
\usepackage{graphicx}
\usepackage{booktabs}
\usepackage{amsmath}
\usepackage{tikz}
\usetikzlibrary{arrows.meta,positioning,calc}

\newcommand{\jnaneshvari}{J\~n\=an\=e\'svar\=i}

\title{Aligning Parallel Literary Texts:\\
Construction and Evaluation of a Marathi--English Corpus}
\ifdefined\arxivversion
\author{Hrishikesh Terdalkar$^{1}$ \quad Vinda Terdalkar \quad Rajesh Terdalkar\\[0.5em]
$^{1}$LTRC, IIIT Hyderabad\\
\texttt{hrishikeshrt@iiit.ac.in}}
\hypersetup{pdftitle={Aligning Parallel Literary Texts: Construction and Evaluation of a Marathi-English Corpus},
pdfauthor={Hrishikesh Terdalkar, Vinda Terdalkar, Rajesh Terdalkar}}
\else
\author{Anonymous ARR submission}
\fi

\begin{document}
\maketitle

\begin{abstract}
Independently digitized literary texts can differ in numbering and
segmentation, making verse identifiers unreliable keys for parallel corpus
construction. We present a Marathi--English resource with 8,824
human-resolved verse-to-passage links, occurrence-specific target identifiers,
and explicit coverage labels. We evaluate how numbering, query
representation, and alignment procedure affect correspondence recovery.
With shared Qwen embeddings, global dynamic programming (DP) and restricted
Vecalign reach 97.98\% and 98.18\% exact-link recall, compared with 23.65\%
for verse-number matching. With LaBSE, DP and restricted Bertalign reach
98.33\% and 97.96\%, respectively.
Modern Marathi explanations improve Qwen-based alignment, while translating
them provides no demonstrated additional benefit for DP. A fixed-hypothesis
reference-substitution analysis finds large score changes with a weak
heuristic, but differences below 0.09 chrF points with DP and Vecalign on a
common subset. The resource comprises correspondence metadata, text-free
vector benchmarks, and software for reproducing alignment experiments.
\end{abstract}

\section{Introduction}

Chapter-and-verse structure can make a literary text appear straightforward
to align across languages. When two editions use the same numbering,
joining on chapter and verse yields a useful initial correspondence.
However, omissions, insertions, repeated numbers, alternative segmentation,
and digitization errors can separate numerical identity from textual
correspondence. A persistent numbering offset affects many verses even
when their individual meanings remain easy to match.

\begin{figure}[t]
\centering
\includegraphics[width=\columnwidth]{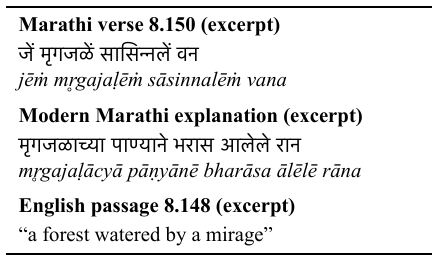}
\caption{A manually matched pair with different verse numbers. The original
verse and its explanation share the mirage-and-forest image with
English passage 8.148.}
\label{fig:example}
\end{figure}

We evaluate alignment methods on \emph{\jnaneshvari{}}, a thirteenth-century
Marathi text, and its English translation. It is among the earliest major
works of Marathi literature, and its language differs substantially from
modern Marathi. The original verses and modern prose explanations come
from a Marathi web presentation. The English passages come from a separate
printed translation \citep{jnaneshvara-1987-jnaneshvari}.
For example, Marathi verse 8.150 corresponds to English passage 8.148:
both describe a forest watered by a mirage (Figure~\ref{fig:example}).
A verse-number join instead selects the wrong passage.

We parsed 9,034 Marathi verses with explanations from 18 chapter pages and
indexed 8,862 English OCR passages. Two human annotators read the sources
and jointly agreed on 8,824 verse-to-passage matches. In 6,737 matched
pairs, the verse numbers differ. The resulting map identifies the specific
English passage occurrence, including cases where a printed number repeats.
These distinctions matter when constructing parallel examples and selecting
English references for translation evaluation.

The contribution is a correspondence resource for historical Marathi and
digital-humanities research. Established alignment methods characterize
its numbering differences, repeated passage occurrences and query
representations. We examine four questions:
(1) How accurately does verse-number matching align passages?
(2) How do alignment methods compare with the same query and target embeddings?
(3) How do query text and encoder choice affect alignment accuracy?
(4) How do incorrect alignments affect machine-translation evaluation scores?

The contributions are:
\begin{itemize}
\item A Marathi--English correspondence resource produced through joint
  human annotation, with occurrence-specific target identifiers and
  explicit labels for unresolved mappings.
\item A reproducible benchmark comparing query representations, encoders,
  and established alignment procedures on fixed reference links and
  chapter candidate pools.
\item Corpus-specific analyses of numbering offsets, alignment errors,
  and reference sensitivity, including the small score differences obtained
  with strong aligner references.
\end{itemize}
The correspondence identifiers, results, software and saved embeddings are
prepared for a planned public release. The vector benchmarks support
reproducing alignment comparisons without model calls or access to the
source texts, which are not redistributed.

The rest of the paper is organized as follows. Section~\ref{sec:related}
reviews related work. Section~\ref{sec:data} describes the sources and
annotation procedure, and Section~\ref{sec:methods} presents the alignment
methods. Section~\ref{sec:evaluation} reports alignment results.
Section~\ref{sec:utility} examines errors and their effects on translation
evaluation, followed by the conclusion in Section~\ref{sec:conclusion}.

\section{Related Work}
\label{sec:related}

\paragraph{Structure and semantic evidence in alignment.}
Bitext alignment has long combined local matching evidence with document
order. \citet{gale-church-1993-program} use sentence lengths in dynamic
programming, while Vecalign \citep{thompson-koehn-2019-vecalign} uses
multilingual sentence embeddings with an approximation to dynamic
programming. Bertalign \citep{liu-zhu-2023-bertalign} first retrieves anchors
and then searches for many-to-many links. SentAlign
\citep{steingrimsson-etal-2023-sentalign} combines LaBSE representations with
search over large document pairs. These methods establish the value of sequence context. Our simple baselines quantify the reliability of numerical
keys, isolated semantic matches and irrevocable forward decisions on the
new resource. 
\paragraph{Literary and verse-structured resources.}
Shared verse structure supports multilingual resource construction, as in
the Bible corpus of \citet{mayer-cysouw-2014-creating}. Itihasa
\citep{aralikatte-etal-2021-itihasa} extracts Sanskrit--English verse pairs
from a bilingual edition whose layout supplies the correspondence. Par3
\citep{thai-etal-2022-exploring} provides parallel literary paragraphs.
Mitrasa\d{m}graha \citep{nehrdich-etal-2026-mitrasamgraha} evaluates Sanskrit--English
alignment across literary domains and reports stronger Bertalign results
than Vecalign. Its broader correspondence settings and metrics differ from
our occurrence-specific one-to-one evaluation. We therefore distinguish
controlled shared-embedding comparisons from system comparisons that also
change the encoder. Our resource adds a manually constructed map for one
historical Marathi work whose independently digitized sources often use
different verse numbers.

\paragraph{Representations and explanatory text.}
LASER \citep{artetxe-schwenk-2019-massively} and LaBSE
\citep{feng-etal-2022-language} provide multilingual representations for
cross-language matching. Translation can supply another matching signal,
and GPT-based sentence alignment has also been explored
\citep{liang-etal-2023-multilingual}. Historical verses additionally have
modern prose explanations that can clarify their content. We compare these
explanations, their English translations and original Marathi verses with
fixed English candidates. A separate LaBSE comparison measures how strongly
the original-verse results depend on the encoder.

\paragraph{Indic corpora and digitization.}
IndicNLP \citep{kunchukuttan-etal-2020-ai4bharat} and the BhashaSutra
survey \citep{kumar-etal-2026-bhashasutra} situate this work within Indian-language
resource construction. Samanantar \citep{ramesh-etal-2022-samanantar}
provides English bitext for eleven Indic languages, including Marathi,
using existing corpora and mined web data. Our map instead resolves
passage occurrences within a single literary work. OCR introduces errors
in both content and numerical markers \citep{nguyen-etal-2021-survey},
and LLM post-correction varies by language and document type
\citep{kanerva-etal-2025-ocr}. Evaluating passage correspondence separately
from text recovery makes these two sources of error distinguishable.

\section{Corpus and Annotation}
\label{sec:data}

\begin{figure*}[t]
\centering
\begin{tikzpicture}[
  font=\footnotesize,
  box/.style={draw=black!55, rounded corners=2pt, line width=0.5pt,
    align=center, inner sep=6pt, text width=2.25cm, minimum height=1.0cm},
  source/.style={box, fill=black!3},
  reference/.style={box, fill=blue!6, draw=blue!50!black},
  prediction/.style={box, fill=black!5},
  arrow/.style={-{Stealth[length=2mm]}, line width=0.6pt, draw=black!65},
  label/.style={font=\footnotesize\bfseries, text=black!70}
]
\node[source] (mr) at (0,1.2)
  {\textbf{Marathi source}\\Web verses and prose};
\node[source] (en) at (0,-1.2)
  {\textbf{English source}\\Scanned translation};
\node[box] (records) at (3.25,0)
  {\textbf{Extraction and OCR}\\Chapter-local records\\Occurrence IDs};
\node[reference] (human) at (6.5,1.2)
  {\textbf{Human annotation}\\Two annotators\\Joint matching};
\node[prediction] (automatic) at (6.5,-1.2)
  {\textbf{Automatic alignment}\\Number / retrieval\\Greedy / DP\\Vecalign / Bertalign};
\node[reference] (manual) at (9.75,1.2)
  {\textbf{Reference links}\\8,824 matched pairs\\Unresolved excluded};
\node[prediction] (predicted) at (9.75,-1.2)
  {\textbf{Predicted links}\\Number or semantic\\alignment};
\node[box] (evaluation) at (13.0,0)
  {\textbf{Evaluation}\\Link precision and recall\\Retrieval and chrF};
\draw[arrow] (mr.east) -- (records.west);
\draw[arrow] (en.east) -- (records.west);
\draw[arrow] (records.east) -- (human.west);
\draw[arrow] (records.east) -- (automatic.west);
\draw[arrow] (human.east) -- (manual.west);
\draw[arrow] (automatic.east) -- (predicted.west);
\draw[arrow] (manual.east) -- (evaluation.west);
\draw[arrow] (predicted.east) -- (evaluation.west);
\node[label, anchor=south] at ($(manual.north)+(-1.625,0.25)$)
  {REFERENCE CONSTRUCTION};
\node[label, anchor=north] at ($(automatic.south)+(1.625,-0.25)$)
  {CONTROLLED COMPARISON};
\end{tikzpicture}
\caption{Corpus construction and evaluation. Annotators match content across
source editions. Their links are resolved to target occurrences for scoring.
Semantic alignment methods share query and target vectors. Queries are
original verses, modern explanations, or their English translations. Reference construction includes
algorithm-assisted range corrections, described in Appendix~\ref{app:annotation}.}
\label{fig:pipeline}
\end{figure*}
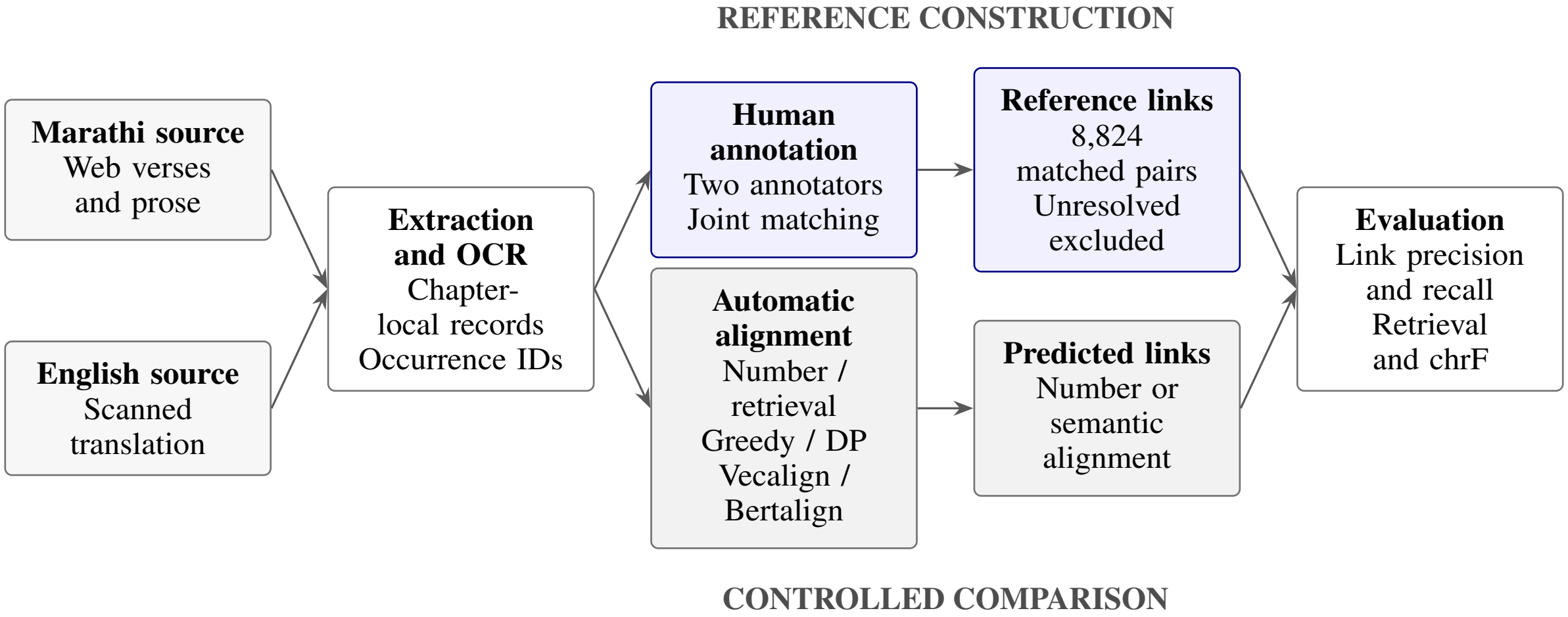

The sources were selected from the publicly accessible material we could
locate and judged suitable for content comparison. The Marathi presentation
provides original verses with modern explanations, and the English source
is an identifiable published translation. This is a study of that source
pair, rather than a survey of available editions. Figure~\ref{fig:pipeline}
outlines corpus construction and evaluation.

\paragraph{Marathi source.}
The Marathi text and modern prose explanations were collected from
18 chapter pages on Sant Sahitya.\footnote{\url{https://www.santsahitya.in/dnyaneshwari-in-marathi/}}
The parser uses Devanagari numbering markers to separate verses from
explanations and distinguish embedded Sanskrit verses from Marathi text.
It produces one record per Marathi verse. The separate
Sanskrit stream is excluded from the alignment evaluation.
The resulting source has 9,034 verse records. Exact chapter URLs and
input hashes are recorded with the resource documentation.

\paragraph{English source.}
The English translation \citep{jnaneshvara-1987-jnaneshvari}
was recovered using OCR from a publicly accessible scan\footnote{\url{https://www.ramakantmaharaj.net/resources/Spiritual_Texts_Misc/Jnaneshvari\%20English\%20Translation\%20by\%20Pradhan\%20sml.pdf}}
and segmented into chapter-local spans.
The indexer distinguishes Roman-numeral markers for embedded Sanskrit
verse translations from Marathi verse markers, excludes notes, and corrects
duplicated-page and numeral-reading errors.
It yields 8,862 English spans associated with Marathi commentary.
Numbered spans need not be complete sentences: a translation can continue
across several verse numbers. The supplied scan also omits printed
pages 178--179 in chapter 8. Missing scan pages do not establish omissions
from the printed edition.

\paragraph{Manual correspondence.}
Two coauthors, both university graduates and native Marathi
speakers, annotated each link jointly through consultation. Both studied Marathi
as their first language through class 10, including formal grammar instruction.
They compared website verses and prose explanations
with the English translation from the book. They read both texts in
full and checked every verse pair, stepping back where needed. Links represent corresponding content, without requiring literal
equivalence between Marathi explanations and English wording. We digitized their decisions as chapter-scoped ranges and singleton pairs. Later rows override earlier ranges, permitting
local departures from numerical identity. Ranges are expanded into
verse-level pairs and resolved against the target index. Repeated target
numbers are retained as distinct occurrences, paired with source verses
in document order. If a target is absent or too few occurrences exist,
the affected mapping remains unresolved.

Validation checks detect unequal range lengths, missing targets,
repeated numbers, and target collisions. Two range-entry errors were
corrected using local content comparison. An automatic global alignment
provided an additional consistency check (Appendix~\ref{app:annotation}).

The resolved map contains 8,824 correspondences (97.68\% coverage),
with disjoint categories summarized in Table~\ref{tab:corpus}.
In chapter 3, Marathi verses 181 and 202 both map to English verse 198,
which has only one indexed occurrence. We exclude these competing links
and three nearby disputed links (180, 182, and 183) from scoring pending
source-level review (Appendix~\ref{app:annotation}).
Of the remaining 205 unresolved records, 169 are absent from the manual map
and 36 refer to numbers absent from the OCR index. Since these records
have no verified counterpart or confirmed absence, we use the term
\emph{unmapped}, reserving \emph{omission} for source-verified cases.

A native Marathi-speaking reader uninvolved in map creation completed
candidate-assisted verification of 200 sampled verses. Among 150 previously
mapped cases, the reader selected the existing target for 138, an alternative
for five, and marked seven unsure. Author source review retained the twelve
flagged links. This is candidate-assisted verification, rather than an
independent reconstruction of the map.
The sampling and candidate-selection protocol is described in
Appendix~\ref{app:annotation}.

\begin{table}[t]
\centering
\setlength{\tabcolsep}{3pt}
\begin{tabular}{lr}
\toprule
Category & Source verses \\
\midrule
Resolved, same verse number & 2,087 \\
Resolved, different verse number & 6,737 \\
Absent from manual map & 169 \\
Target absent from OCR index & 36 \\
Deferred review & 5 \\
\midrule
Total & 9,034 \\
\bottomrule
\end{tabular}
\caption{Disjoint annotation categories. Identity and divergence regions
include only resolved correspondences.}
\label{tab:corpus}
\end{table}

\begin{figure*}[t]
\centering
\includegraphics[width=\textwidth]{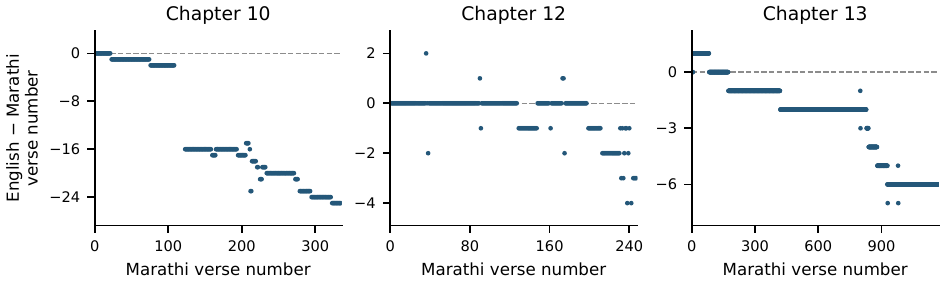}
\caption{Verse-number offsets in three illustrative chapters. Each point is
a resolved manual link, with offset defined as English minus Marathi verse
number. The dashed line marks equal numbering. Unmapped records are omitted.
}
\label{fig:offsets}
\end{figure*}

Figure~\ref{fig:offsets} shows the structure of numbering differences.
Chapter 10 has several offset changes, chapter 12 has local exceptions
around mostly equal numbering, and chapter 13 has long stretches with
constant offsets. These patterns motivate evaluating semantic alignment
alongside verse-number matching.

\paragraph{Translation queries.}
We generate English queries from modern Marathi explanations using
GPT-OSS 120B through Ollama's cloud service.\footnote{\url{https://ollama.com/library/gpt-oss:120b-cloud}}
Verse 7.174 uses its original
text because its explanation was unavailable. Source repairs and generation
settings are documented in Appendix~\ref{app:provenance}.

\section{Alignment Methods}
\label{sec:methods}

Let $x_1,\ldots,x_n$ be source queries and $y_1,\ldots,y_m$ target OCR
spans in chapter order. With embedding function $e(\cdot)$, we score each
pair by cosine similarity:
\begin{equation}
s_{ij} = \frac{e(x_i)^{\top} e(y_j)}
              {\lVert e(x_i)\rVert_2\,\lVert e(y_j)\rVert_2}.
\end{equation}
We use \texttt{qwen3-embedding:0.6b}
\citep{zhang-etal-2025-qwen3embedding} with 1,024-dimensional vectors,
no instruction prefix, and truncation disabled. The primary comparison
holds query and target vectors fixed to separate alignment scoring and
search from representation choice. We additionally replace Qwen with LaBSE
for original-verse retrieval, DP and restricted Bertalign, retaining the same
segments and references (Section~\ref{sec:encoders}). Model and input hashes
are recorded with the vector caches.

\paragraph{Number matching.}
Each source verse is assigned the target with the same printed number
if one exists. Repeated occurrences are consumed in document order.
This baseline measures the utility of the apparent numeric key without
semantic similarity or offset correction.

\paragraph{Independent retrieval.}
Each query chooses the highest-scoring target in its chapter,
independently of other queries. This permits duplicate target choices
and nonmonotonic assignments. A thresholded variant abstains when
its maximum cosine is below 0.45.

\paragraph{Controlled forward search.}
The search cursor starts at the first target. For each source verse,
the search considers the cursor through the next $w$ targets, with
$w=6+|n-m|$. The highest-scoring candidate is accepted only if its
cosine is at least 0.45. Otherwise the verse remains unmatched and
the cursor does not advance. Acceptance moves the cursor past the
chosen target. A number-preference variant restricts candidates to
same-number targets whenever such targets exist within the window.
The variant without this preference scores the entire window.
Neither controlled variant interpolates gaps or repairs earlier choices.

Accepted targets cannot be revisited. An incorrect forward jump can
therefore exclude correct targets for subsequent verses, even when the
procedure permits abstention.

\paragraph{Global sequence alignment.}
The baseline finds a globally optimal monotonic path with one-to-one
matches and skips on either side. With gap cost $g$, its recurrence is
\begin{align}
D_{ij}=\max\{&D_{i-1,j-1}+s_{ij},\nonumber\\
            &D_{i-1,j}-g,\ D_{i,j-1}-g\}.
\end{align}
The boundaries are $D_{i0}=-ig$, $D_{0j}=-jg$, and $D_{00}=0$.
Traceback recovers the assigned target occurrence or a source skip.
The primary setting is $g=0.45$. Although numerically equal to the
greedy acceptance threshold, it is a different parameter: a positive
cosine below 0.45 can still be matched by DP. We report an exploratory
gap-cost sweep without selecting its best setting as a held-out result.
The implementation uses $O(nm)$ time and space per chapter.

\paragraph{Vecalign.}
We use the published implementation at commit
\texttt{f3726275}.\footnote{\url{https://github.com/thompsonb/vecalign/commit/f37262758955133d0c9ef1fdff45eba25842a62c}}
It uses the same query and target vectors, random seed 42, deletion percentile 0.2,
search half-width 6, and a full-DP size limit of 300.
The final match transition is restricted to $(1,1)$, with source and
target skips available. This restriction matches the one-to-one links recorded in the manual map.

\paragraph{Bertalign.}
We run Bertalign's two-pass search on the same \texttt{qwen3-embedding:0.6b}
vectors, with one-to-one links and its default top-three anchors,
second-pass window of five, skip score $-0.1$, margin scoring, and length
penalty. All aligners share these embeddings, so differences come from
scoring and search. Bertalign's default LaBSE encoder would also change the
representation. Implementation and scoring details are in
Appendix~\ref{app:provenance}.

\paragraph{Heuristic aligner.}
Before manual annotation, we aligned the corpus with a windowed heuristic
aligner. It scores candidates by the maximum cosine over several
translations, optionally including the Marathi explanation, prefers
same-number candidates, abstains below a threshold, interpolates
equal-length gaps between anchors, and applies local repair. We use its
stored outputs as a noisy reference in Section~\ref{sec:utility} and to
select disagreement cases for verification (Appendix~\ref{app:annotation}).

\section{Evaluation}
\label{sec:evaluation}

\paragraph{Occurrence-aware correspondence metrics.}
A target identifier contains chapter, printed number, a digest of its
text, and an occurrence suffix. This distinguishes different spans
sharing a printed number and survives unrelated index insertions.
An exact correct link requires both the source verse and target
occurrence to agree with the resolved manual map. Heuristic-aligner outputs
are recovered from their stored English text only when it identifies
a unique target. Ambiguous nonempty predictions count as incorrect
predicted links. Stored row offsets are not trusted because the target
index was regenerated after the heuristic aligner was run.

Precision is correct links divided by predicted links on the 8,824
manually mapped verses. Recall is correct links divided by those
8,824 verses. An abstention is a recall error. F1 is their harmonic
mean. These metrics are \emph{conditional on resolved manual mappings}.
They do not measure false alignments on all possible omission cases.
Unresolved and deferred references are excluded from link scoring.
Full sequences are retained for search. Coverage is reported separately
over all 9,034 source verses.
The identity region comprises the 2,087 resolved pairs with equal
printed numbers. The divergence region comprises the other 6,737 pairs.

\begin{table*}[t]
\centering
\begin{tabular}{lrrrrr}
\toprule
Method & Precision & Recall & F1 & Identity recall & Divergence recall \\
\midrule
Number only & 24.03 & 23.65 & 23.84 & 100.00 & 0.00 \\
Independent retrieval & 21.69 & 21.69 & 21.69 & 25.73 & 20.44 \\
Greedy, number preference & 65.11 & 6.47 & 11.77 & 23.29 & 1.26 \\
Greedy, no number preference & 46.16 & 5.66 & 10.08 & 15.43 & 2.63 \\
Global DP & 98.69 & 97.98 & 98.33 & 99.57 & 97.49 \\
Vecalign (1:1 + skips) & 98.76 & 98.18 & 98.47 & 99.66 & 97.71 \\
Bertalign (1:1 + skips) & 97.67 & 95.66 & 96.66 & 98.66 & 94.73
\\
\bottomrule
\end{tabular}
\caption{Primary comparison using original Marathi verses without trailing
numbering markers, shared Qwen embeddings, and identical English OCR candidates. All values are percentages.
Link metrics are conditional on resolved manual correspondences.}
\label{tab:comparison}
\end{table*}

\paragraph{Results.}
Number matching achieves 23.65\% recall overall: it is correct in the
identity region but cannot recover nonidentity numbering correspondences
(Table~\ref{tab:comparison}). Original-verse retrieval reaches 21.69\%,
with 25.73\% recall in the identity region and 20.44\% in the divergence
region. Requiring a retrieval cosine of at least 0.45 gives 26.34\% precision,
19.32\% recall, and 73.17\% coverage.
Global DP reaches 97.98\%, restricted Vecalign reaches 98.18\%,
and restricted Bertalign reaches 95.66\%. DP and Vecalign recover most
links even where printed verse numbers differ.

Exploratory structural controls use no semantic scores or gold offsets.
Matching document indices achieves 22.06\% recall. Proportional position
matching, selecting target $\lfloor(i+0.5)m/n\rfloor$ for zero-based source
index $i$, achieves 33.19\%. The latter permits repeated targets.
With all match scores fixed to one, the same DP recurrence and gap cost
achieve 19.37\% (ties broken deterministically).
The large gap between these controls and semantic DP shows that order
alone does not explain its accuracy. Sequence context makes the semantic
scores useful even when the correct passage is usually not the top-ranked
candidate for an individual verse.

Greedy search reaches 6.47\% recall with number preference and 5.66\%
without it. An unrestricted forward candidate pool reaches only 0.23\%:
a locally attractive distant match can consume many intervening targets.
Retrieval avoids this failure because every query sees the whole chapter.

Coverage is 98.07\% for number matching, 100\% for independent retrieval,
9.80\% and 12.12\% for greedy search with and without number preference,
98.07\% for both DP and Vecalign, and 96.69\% for Bertalign.
Of the 210 unscored source records, DP proposes links for 99, Vecalign
for 88, Bertalign for 93, and number matching for 176. These links are
excluded from precision and recall. Candidate-assisted review suggested
matches for 18 of 50 sampled unmapped records, pending review
(Appendix~\ref{app:annotation}).
The heuristic aligner reaches 17.94\% recall with 75.73\%
coverage. Its outputs are used in the downstream reference-substitution
experiment.

\paragraph{Uncertainty and sensitivity.}
We use a paired chapter-cluster bootstrap with 2,000 resamples and seed
42, preserving within-chapter correlation. The 95\% percentile interval
for original-verse recall is 97.17--98.51\% for global DP and
97.44--98.65\% for restricted Vecalign. The paired interval for
Vecalign minus DP is $+0.05$ to $+0.44$ percentage points. For translated
explanations it is $-0.02$ to $+0.44$ points. Vecalign's advantage is
small. For original verses the interval excludes zero, and Vecalign is never
below DP in any chapter (Appendix~\ref{app:chapters}). The intervals reflect chapter-level
variation only. They do not cover other works or annotation error.
DP recall remains between 97.77\% and 97.98\% over the exploratory
gap-cost sweep (Table~\ref{tab:sensitivity}).

\begin{table}[t]
\centering
\begin{tabular}{rrr}
\toprule
Gap cost & Recall (\%) & Coverage (\%) \\
\midrule
0.00 & 97.97 & 97.99 \\
0.15 & 97.98 & 98.07 \\
0.45 & 97.98 & 98.07 \\
0.90 & 97.77 & 98.09
\\
\bottomrule
\end{tabular}
\caption{Exploratory DP gap-cost sensitivity on the same corpus.}
\label{tab:sensitivity}
\end{table}

\IfFileExists{generated_inputs.tex}{
\subsection{Query-input comparison}
\label{sec:inputs}
We compare original Marathi verses, modern Marathi explanations, and their
GPT-OSS translations using global DP with gap cost 0.45. Conditions share
the embedding model, English target vectors, and manual references
(Table~\ref{tab:inputs}). Raw verse queries omit the trailing verse-number
marker. The explanation-based conditions retain the original-verse fallback
at 7.174.
\begin{table}[t]
\centering\small
\setlength{\tabcolsep}{2pt}
\begin{tabular}{lrrrr}
\toprule
Query & Retr. & DP & Vec. & Bert. \\
\midrule
Original Marathi verse & 21.69 & 97.98 & 98.18 & 95.66 \\
Modern Marathi explanation & 44.47 & 98.59 & 98.69 & 98.67 \\
Translated explanation & 76.50 & 98.70 & 98.80 & 98.86
\\
\bottomrule
\end{tabular}
\caption{Mapped-link recall (\%) by query representation. All methods
share Qwen embeddings and English targets. All three query conditions use identical references and candidate pools.}
\label{tab:inputs}
\end{table}
Original verse queries reach 97.98\% DP recall, compared with 98.59\% for
direct Marathi explanations. The paired chapter-bootstrap interval for the
verse-minus-explanation difference is $-1.10$ to $-0.28$ percentage points.
Explanation-based queries improve recall in this corpus.
Direct explanations and GPT-OSS translations differ by only 0.11 points,
with a paired interval of $-0.27$ to $+0.04$ points for direct minus
translated queries. For DP, translation generation provides no demonstrated advantage.
For independent retrieval, however, translating explanations raises recall
from 44.47\% to 76.50\%. Sequence context reduces the effect of this
difference in per-pair matching accuracy. Adding Qwen's recommended retrieval
instruction to original-verse queries raises top-one retrieval to 26.41\%
and DP recall to 98.12\%.

Bertalign reaches 95.66\% on original verses and 98.86\% on translated
explanations. Disabling both margin and length scoring gives 95.78\% and
98.81\%, respectively. The control recovers little of the raw-verse gap
to DP, so those scoring terms do not account for most of the difference.
Its first pass relies on top-three retrieval anchors, so poorer raw-verse
retrieval may constrain the later search path.

}{}

\subsection{Encoder comparison}
\label{sec:encoders}

We repeat original-verse retrieval, DP and restricted Bertalign with native
LaBSE representations on the same segments, chapter pools and 8,824
resolved references. Query hashes and alignment settings are unchanged.
LaBSE uses 768-dimensional float32 vectors and a 256-token limit, which
no input exceeds (Appendix~\ref{app:provenance}).

\begin{table}[t]
\centering\small
\setlength{\tabcolsep}{3pt}
\begin{tabular}{lrrr}
\toprule
& Qwen & \multicolumn{2}{c}{LaBSE} \\
Method & Recall & Recall & Precision \\
\midrule
Independent retrieval & 21.69 & 39.39 & 39.39 \\
Global DP & 97.98 & 98.33 & 98.93 \\
Bertalign (1:1 + skips) & 95.66 & 97.96 & 99.01
\\
\bottomrule
\end{tabular}
\caption{Original-verse encoder comparison (\%). Precision and recall are
conditional on the same 8,824 resolved references. Bertalign uses native
LaBSE representations with the restricted correspondence protocol.}
\label{tab:encoders}
\end{table}

LaBSE improves retrieval and Bertalign recall by 17.70 and 2.30 percentage
points, respectively (Table~\ref{tab:encoders}). Its Bertalign cosine-only
control reaches 98.10\%. The comparison remains restricted to one-to-one
links and skips. Both encoders support high DP recall, while independent
retrieval remains substantially weaker. LaBSE retrieval exceeds the
33.19\% proportional-position baseline, whereas Qwen retrieval falls below it.

\subsection{Chapter-level results}

Appendix~\ref{app:chapters} reports primary per-chapter results. Chapter 12
has the lowest DP and Vecalign recall (92.12\%). In chapter 10, Vecalign
reaches 94.14\%, versus 93.49\% for DP. Both reach 98.71\% in chapter 13,
despite its large numbering offsets (Figure~\ref{fig:offsets}).

\section{Error Analysis and Applications}
\label{sec:utility}

\paragraph{Source-query defects and residual errors.}
In chapter 7, explanations preceding their verses had been attached to
adjacent records. Correcting these associations raised translated-query
DP recall from 80.49\% to 98.05\%, with manual links unchanged.
The corrected conditions use ten regenerated explanation translations and
the original-verse fallback at 7.174 (Appendix~\ref{app:provenance}).

In the primary original-verse condition, DP makes 178 mapped-link errors
and Vecalign makes 161. Of DP's errors, 63 skip a mapped verse and 115
select a wrong target. Every wrong target lies within six positions of the
correct one, 88 are off by one, and 54 occur within three verses of an
unscored record. Errors cluster in runs, with 88 falling in runs of three
or more consecutive verses. Every Vecalign error is also a DP error, including four in chapter 7 and
19 in chapter 12, which contains eight adjacent nonincreasing reference
transitions. For example, source 12.36
maps to English 38, while source 12.38 maps to English 36. Sources 12.90
and 12.91 similarly map to English 91 and 90. A monotonic path cannot recover both links in either reversed pair.
Because of such reversals, no monotonic one-to-one aligner can exceed 8,793
correct links (99.65\%). DP and Vecalign fall 147 and 130 links short of
this ceiling.

A translated-query cursor trace in Appendix~\ref{app:diagnostics} illustrates
how an accepted forward jump can make subsequent correct targets
unreachable. Global DP recovers the manual links in that interval.

\subsection{Effect on chrF}

We score identical corrected GPT-OSS hypotheses against manual,
heuristic-aligner, DP and Vecalign references. The strong aligners use
GPT-OSS-translated explanation queries. Requiring all references and the
hypothesis gives 6,669 verses: 1,672 in the identity region and 4,997 in
the divergence region. We compute corpus chrF \citep{popovic-2015-chrf}
with SacreBLEU 2.5.1 \citep{post-2018-call}, character order six,
word order zero and $\beta=2$.

\begin{table}[t]
\centering\small
\setlength{\tabcolsep}{3pt}
\begin{tabular}{lrrrr}
\toprule
Region & Manual & Heur. & DP & Vecalign \\
\midrule
Identity & 33.01 & 32.00 & 33.00 & 33.00 \\
Divergence & 32.95 & 21.62 & 32.87 & 32.90 \\
\bottomrule
\end{tabular}
\caption{chrF on the common four-reference population: 1,672 identity
and 4,997 divergence records. This population excludes 30 records from
Table~\ref{tab:chrf}. Heur.: heuristic aligner.}
\label{tab:strong_chrf}
\end{table}

On this common population, DP and Vecalign scores differ from the manual
reference by less than 0.09 points in either region. The weak heuristic
substantially depresses divergence-region chrF, whereas established
aligners largely preserve the aggregate score. Appendix~\ref{app:diagnostics}
reports the larger manual-versus-heuristic paired population.
The hypotheses also serve as alignment queries, so this experiment
measures reference sensitivity rather than translation quality or model
rankings.

\subsection{Corpus utility and further uses}

Translated-explanation retrieval places the correct target in its top one,
three and five candidates for 76.50\%, 86.47\% and 90.04\% of mapped
queries. Original-verse Qwen queries reach 21.69\%, 33.65\% and 39.71\%
on the same references and chapter pools. These rankings characterize
candidate-list coverage for annotation interfaces.

\paragraph{Implications for corpus construction.}
Retrieval supplies candidate passages for annotation, while global
alignment supplies chapter-wide assignments. Direct modern Marathi
explanation embeddings give comparable global-alignment results without
translation generation. Translation improves top-one retrieval recall from
44.47\% to 76.50\%, making it useful for preparing annotator candidate lists.

\paragraph{Further annotation and evaluation.}
The remaining errors suggest reviewing reordered links and disagreements
between aligners, alongside source-level checks of unmapped records.
An expanded map could represent split and merged passages rather than
forcing a single target per verse. Evaluation would then need to score sets
of passages and allow local reordering. Raw-verse retrieval remains difficult with either evaluated encoder.

With source-text access, the links support passage comparison and could
provide training examples for alignment or translation adaptation, using
separate training and evaluation splits. The manual links mark corresponding
content, and many are not literal translations of individual verses.
Passage-level applications should retain context where English translations
span several verse numbers.

\section{Conclusion}
\label{sec:conclusion}

We present 8,824 human-resolved Marathi--English links with
occurrence-specific targets and explicit coverage labels. Verse-number
matching recovers 23.65\% of links. Shared-Qwen DP and restricted Vecalign
reach 97.98\% and 98.18\% recall. LaBSE raises DP to 98.33\% and
restricted Bertalign to 97.96\%, showing that encoder choice matters to
the comparison. Modern explanations improve Qwen-based alignment without
a demonstrated additional DP benefit from translation. Strong-aligner
references produce chrF scores within 0.09 points of manual references
on the common subset. The map and vector benchmarks support reproducible
correspondence evaluation, historical Marathi retrieval and passage review.

\clearpage
\section*{Limitations}

\paragraph{Annotation reliability.}
Two annotators produced the correspondence table by consensus.
We coordinated and digitized the annotation. Separate initial judgments
were not recorded, so inter-annotator agreement cannot be computed.
Candidate-assisted review flagged 12 of 150 previously mapped cases.
We retained the flagged mappings after source comparison
(Appendix~\ref{app:annotation}). Because the shortlist includes existing
manual targets, the review measures candidate-assisted verification.
An unassisted reliability estimate would require separate reader judgments.
Range corrections used the same global aligner later evaluated against the
map. Its agreement is therefore a consistency check and does not validate
the map independently. Excluding those 264 records yields similar recall
(Appendix~\ref{app:annotation}).

\paragraph{Unresolved and complex correspondences.}
Link precision and recall use records with resolved manual references.
Evaluating omission detection would additionally require source-verified
labels for the unmapped records.
The map and global baseline represent only one-to-one links and skips.
Split, merged, and reordered correspondences may require a richer
annotation scheme and evaluation of many-to-many alignment.

\paragraph{Scope and model provenance.}
The study covers one literary work, one Marathi web presentation,
and one English translation. Distinguishing edition differences from OCR
and segmentation errors would require checking against additional editions
and page-level transcriptions. The primary comparison uses shared Qwen
vectors, supplemented by a native-LaBSE comparison for retrieval, DP and
Bertalign. The one-to-one reference scheme leaves the aligners' broader
many-to-many capabilities unevaluated.
Heuristic-aligner comparisons use stored outputs without the original
run configuration or candidate scores, limiting analysis of individual errors.
Reported script runtimes exclude the original translation-generation
and embedding costs. Chapter-bootstrap intervals do not measure
annotation uncertainty or variation across other works.

\paragraph{Resource access.}
Metadata, results, software and embeddings are provided without full source
texts. The vectors reproduce alignment search and link metrics. Source
extraction, translation and new embeddings require the cited texts and
additional inputs.

\ifdefined\arxivversion
\newpage
\section*{Author Contributions}
Hrishikesh Terdalkar conceptualized the study, coordinated and digitized
the annotation, conducted the computational experiments and wrote the
manuscript. Vinda Terdalkar and Rajesh Terdalkar jointly annotated the
Marathi--English correspondences and interpreted the source passages.
\fi

\section*{Ethical Considerations}

Automated extraction, translation, and alignment can introduce errors in
passage content and correspondence. Downstream analyses should retain source
identifiers and consult the original passages where textual accuracy matters. The annotators participated as volunteers. The verification
reader was a native Marathi speaker uninvolved in map creation. The annotation records prepared for distribution contain no reader names or contact details.

Generative AI assisted language editing and rephrasing of the manuscript,
and implementation and debugging of the evaluation scripts. Evaluation
outputs were checked through tests and reproducibility checks. The authors reviewed and validated the
AI-assisted outputs and take responsibility for the methodology, claims,
citations, and reported results.

\bibliography{papers}

@book{jnaneshvara-1987-jnaneshvari,
  author = {Jnaneshvara},
  title = {Jnaneshvari (Bhavarthadipika)},
  year = {1987},
  publisher = {State University of New York Press},
  address = {Albany},
  note = {Translated from the Marathi by V. G. Pradhan; edited, with an introduction, by H. M. Lambert},
  isbn = {0-88706-488-4}
}

@article{zhang-etal-2025-qwen3embedding,
  title = {{Qwen3} Embedding: Advancing Text Embedding and Reranking Through Foundation Models},
  author = {Zhang, Yanzhao and Li, Mingxin and Long, Dingkun and Zhang, Xin and Lin, Huan and Yang, Baosong and Xie, Pengjun and Yang, An and Liu, Dayiheng and Lin, Junyang and Huang, Fei and Zhou, Jingren},
  journal = {arXiv preprint arXiv:2506.05176},
  year = {2025},
  url = {https://arxiv.org/abs/2506.05176}
}

@inproceedings{popovic-2015-chrf,
  title = {chr{F}: character n-gram {F}-score for automatic {MT} evaluation},
  author = {Popovi{\'c}, Maja},
  booktitle = {Proceedings of the Tenth Workshop on Statistical Machine Translation},
  year = {2015},
  pages = {392--395},
  publisher = {Association for Computational Linguistics},
  doi = {10.18653/v1/W15-3049},
  address = {Lisbon, Portugal},
  url = {https://aclanthology.org/W15-3049/}
}

@inproceedings{post-2018-call,
  title = {A Call for Clarity in Reporting {BLEU} Scores},
  author = {Post, Matt},
  booktitle = {Proceedings of the Third Conference on Machine Translation: Research Papers},
  year = {2018},
  pages = {186--191},
  publisher = {Association for Computational Linguistics},
  doi = {10.18653/v1/W18-6319},
  address = {Brussels, Belgium},
  url = {https://aclanthology.org/W18-6319/}
}

@article{gale-church-1993-program,
  title     = {A Program for Aligning Sentences in Bilingual Corpora},
  author    = {Gale, William A. and Church, Kenneth W.},
  journal   = {Computational Linguistics},
  volume    = {19},
  number    = {1},
  pages     = {75--102},
  year      = {1993},
  publisher = {MIT Press},
  address   = {Cambridge, MA},
  url       = {https://aclanthology.org/J93-1004/}
}

@inproceedings{mayer-cysouw-2014-creating,
  title     = {Creating a massively parallel {B}ible corpus},
  author    = {Mayer, Thomas and Cysouw, Michael},
  booktitle = {Proceedings of the Ninth International Conference on Language Resources and Evaluation ({LREC}'14)},
  pages     = {3158--3163},
  year      = {2014},
  address   = {Reykjavik, Iceland},
  publisher = {European Language Resources Association (ELRA)},
  url       = {https://aclanthology.org/L14-1215/}
}

@inproceedings{thompson-koehn-2019-vecalign,
  title     = {{Vecalign}: Improved Sentence Alignment in Linear Time and Space},
  author    = {Thompson, Brian and Koehn, Philipp},
  booktitle = {Proceedings of the 2019 Conference on Empirical Methods in Natural Language Processing and the 9th International Joint Conference on Natural Language Processing ({EMNLP}-{IJCNLP})},
  pages     = {1342--1348},
  year      = {2019},
  address   = {Hong Kong, China},
  publisher = {Association for Computational Linguistics},
  doi       = {10.18653/v1/D19-1136},
  url       = {https://aclanthology.org/D19-1136/}
}

@article{artetxe-schwenk-2019-massively,
  title     = {Massively Multilingual Sentence Embeddings for Zero-Shot Cross-Lingual Transfer and Beyond},
  author    = {Artetxe, Mikel and Schwenk, Holger},
  journal   = {Transactions of the Association for Computational Linguistics},
  volume    = {7},
  pages     = {597--610},
  year      = {2019},
  publisher = {MIT Press},
  address   = {Cambridge, MA},
  doi       = {10.1162/tacl_a_00288},
  url       = {https://aclanthology.org/Q19-1038/}
}

@inproceedings{feng-etal-2022-language,
  title     = {Language-agnostic {BERT} Sentence Embedding},
  author    = {Feng, Fangxiaoyu and Yang, Yinfei and Cer, Daniel and Arivazhagan, Naveen and Wang, Wei},
  booktitle = {Proceedings of the 60th Annual Meeting of the Association for Computational Linguistics (Volume 1: Long Papers)},
  pages     = {878--891},
  year      = {2022},
  address   = {Dublin, Ireland},
  publisher = {Association for Computational Linguistics},
  doi       = {10.18653/v1/2022.acl-long.62},
  url       = {https://aclanthology.org/2022.acl-long.62/}
}

@inproceedings{liang-etal-2023-multilingual,
  title     = {Multi-Lingual Sentence Alignment with {GPT} Models},
  author    = {Liang, Xiao and Khaw, Yen-Min Jasmina and Liew, Soung-Yue and Tan, Tien-Ping and Qin, DongHong},
  booktitle = {2023 4th International Conference on Artificial Intelligence and Data Sciences ({AiDAS})},
  pages = {218--223},
  doi = {10.1109/AiDAS60501.2023.10284652},
  year      = {2023},
  publisher = {IEEE},
  url       = {https://ieeexplore.ieee.org/document/10284652/}
}

@article{kunchukuttan-etal-2020-ai4bharat,
  title   = {{AI4Bharat}-{IndicNLP} Corpus: Monolingual Corpora and Word Embeddings for {I}ndic Languages},
  author  = {Kunchukuttan, Anoop and Kakwani, Divyanshu and Golla, Satish and N.C., Gokul and Bhattacharyya, Avik and Khapra, Mitesh M. and Kumar, Pratyush},
  journal = {arXiv preprint arXiv:2005.00085},
  year    = {2020},
  url     = {https://arxiv.org/abs/2005.00085}
}

@inproceedings{kumar-etal-2026-bhashasutra,
  title   = {{BhashaSutra}: A Task-Centric Unified Survey of {I}ndian {NLP} Datasets, Corpora, and Resources},
  author  = {Kumar, Raghvendra and Raj, Devankar and Saha, Sriparna},
  booktitle = {Proceedings of the 64th Annual Meeting of the Association for Computational Linguistics (Volume 1: Long Papers)},
  pages = {11998--12064},
  address = {San Diego, California, United States},
  publisher = {Association for Computational Linguistics},
  year    = {2026},
  doi     = {10.18653/v1/2026.acl-long.551},
  url     = {https://aclanthology.org/2026.acl-long.551/}
}

@article{nguyen-etal-2021-survey,
  title     = {Survey of Post-{OCR} Processing Approaches},
  author    = {Nguyen, Thi Tuyet Hai and Jatowt, Adam and Coustaty, Mickael and Doucet, Antoine},
  journal   = {ACM Computing Surveys},
  volume    = {54},
  number    = {6},
  pages     = {124:1--124:37},
  year      = {2021},
  publisher = {ACM},
  doi       = {10.1145/3453476},
  url       = {https://dl.acm.org/doi/10.1145/3453476}
}

@inproceedings{kanerva-etal-2025-ocr,
  title     = {{OCR} Error Post-Correction with {LLM}s in Historical Documents: No Free Lunches},
  author    = {Kanerva, Jenna and Ledins, Cassandra and K{\"a}pyaho, Siiri and Ginter, Filip},
  booktitle = {Proceedings of the Third Workshop on Resources and Representations for Under-Resourced Languages and Domains (RESOURCEFUL-2025)},
  pages = {38--47},
  address = {Tallinn, Estonia},
  publisher = {University of Tartu Library, Estonia},
  year      = {2025},
  url       = {https://aclanthology.org/2025.resourceful-1.8/}
}

@article{ramesh-etal-2022-samanantar,
    title = "Samanantar: The Largest Publicly Available Parallel Corpora Collection for 11 {I}ndic Languages",
    author = "Ramesh, Gowtham  and
      Doddapaneni, Sumanth  and
      Bheemaraj, Aravinth  and
      Jobanputra, Mayank  and
      AK, Raghavan  and
      Sharma, Ajitesh  and
      Sahoo, Sujit  and
      Diddee, Harshita  and
      J, Mahalakshmi  and
      Kakwani, Divyanshu  and
      Kumar, Navneet  and
      Pradeep, Aswin  and
      Nagaraj, Srihari  and
      Deepak, Kumar  and
      Raghavan, Vivek  and
      Kunchukuttan, Anoop  and
      Kumar, Pratyush  and
      Khapra, Mitesh Shantadevi",
    editor = "Roark, Brian  and
      Nenkova, Ani",
    journal = "Transactions of the Association for Computational Linguistics",
    volume = "10",
    year = "2022",
    address = "Cambridge, MA",
    publisher = "MIT Press",
    url = "https://aclanthology.org/2022.tacl-1.9/",
    doi = "10.1162/tacl_a_00452",
    pages = "145--162"
}

@article{liu-zhu-2023-bertalign,
  author = {Liu, Lei and Zhu, Min},
  title = {{Bertalign}: Improved word embedding-based sentence alignment for {Chinese}--{English} parallel corpora of literary texts},
  journal = {Digital Scholarship in the Humanities},
  volume = {38},
  number = {2},
  pages = {621--634},
  year = {2023},
  doi = {10.1093/llc/fqac089},
  url = {https://doi.org/10.1093/llc/fqac089}
}

@inproceedings{thai-etal-2022-exploring,
  title = {Exploring Document-Level Literary Machine Translation with Parallel Paragraphs from World Literature},
  author = {Thai, Katherine and Karpinska, Marzena and Krishna, Kalpesh and Ray, Bill and Inghilleri, Moira and Wieting, John and Iyyer, Mohit},
  booktitle = {Proceedings of the 2022 Conference on Empirical Methods in Natural Language Processing},
  year = {2022},
  address = {Abu Dhabi, United Arab Emirates},
  publisher = {Association for Computational Linguistics},
  pages = {9882--9902},
  doi = {10.18653/v1/2022.emnlp-main.672},
  url = {https://aclanthology.org/2022.emnlp-main.672/}
}

@inproceedings{aralikatte-etal-2021-itihasa,
  title = {{Itihasa}: A large-scale corpus for {Sanskrit} to {English} translation},
  author = {Aralikatte, Rahul and de Lhoneux, Miryam and Kunchukuttan, Anoop and S{\o}gaard, Anders},
  booktitle = {Proceedings of the 8th Workshop on Asian Translation (WAT2021)},
  year = {2021},
  address = {Online},
  publisher = {Association for Computational Linguistics},
  pages = {191--197},
  doi = {10.18653/v1/2021.wat-1.22},
  url = {https://aclanthology.org/2021.wat-1.22/}
}

@inproceedings{steingrimsson-etal-2023-sentalign,
  title = {{SentAlign}: Accurate and Scalable Sentence Alignment},
  author = {Steingrimsson, Steinthor and Loftsson, Hrafn and Way, Andy},
  booktitle = {Proceedings of the 2023 Conference on Empirical Methods in Natural Language Processing: System Demonstrations},
  year = {2023},
  address = {Singapore},
  publisher = {Association for Computational Linguistics},
  pages = {256--263},
  doi = {10.18653/v1/2023.emnlp-demo.22},
  url = {https://aclanthology.org/2023.emnlp-demo.22/}
}

@inproceedings{nehrdich-etal-2026-mitrasamgraha,
  title = {{Mitrasamgraha}: A Comprehensive Classical {Sanskrit} Machine Translation Dataset},
  author = {Nehrdich, Sebastian and Allport, David and Sandhan, Jivnesh and Jagadeeshan, Manoj Balaji and Kumar, Sujeet and Sellmer, Sven and Goyal, Pawan and Keutzer, Kurt},
  booktitle = {Proceedings of the Eleventh Conference on Machine Translation},
  year = {2026},
  pages = {514--526},
  publisher = {Association for Computational Linguistics},
  url = {https://www2.statmt.org/wmt26/pdf/2026.wmt-1.27.pdf}
}

\appendix

\section{Annotation Validation}
\label{app:annotation}

Two inconsistent range entries were corrected before the reported
evaluation. In chapter 12, the English range paired with Marathi
129--147 was changed from 28--146 to 128--146, restoring equal lengths
of 19 verses. Content comparison supported the missing leading digit.
In chapter 13, the Marathi range paired with English 173--417 was
changed from 172--418 to 174--418, restoring equal lengths of 245.
The corrected map treats source 173 and 419 as unmapped around that
block.
These corrections restored 264 previously unresolved records and raised
map coverage from 94.8\% to 97.7\%. Global alignment provided an additional
consistency check for these corrections.
Excluding these 264 records from scoring while retaining the complete
search sequences leaves 8,560 mapped references. In the primary
original-verse condition, DP recall is 97.96\% and Vecalign recall
is 98.15\%. The corresponding translated-explanation recalls
are 98.67\% and 98.77\%.

The chapter 3 collision described in Section~\ref{sec:data} stays excluded
until the source passages show whether it is an entry error or a local
reordering.

For a 200-verse third-party verification sample, the interface presents ten
unlabelled candidates: five similarity-retrieved spans, the manual target
when available, and randomly sampled same-chapter spans to fill the list.
Candidates are deduplicated and displayed in source order with no
preselection. The full chapter remains accessible. The sample contains 50 records from each of four strata:
method disagreement between the heuristic aligner and global DP,
previously unmapped, identical numbering, and different numbering,
sampled in that order without overlap (seed 42).
The sample was drawn from the DP run before the source-query corrections. All 200 records received
decisions. Of the 150 previously mapped records, the reader selected the
existing target in 138 cases, an alternative in five, and marked seven
unsure. We read the source passages for the 12 flagged cases and retained
the existing links.
The dataset preserves the reader's initial responses and the review
as separate records.

Among the 50 previously unmapped records, the reader proposed matches for
18 and left 32 unresolved. The proposed links await source comparison and
review before inclusion in the reference map. Because the strata are
equally sized and candidates included the manual target, this measures
assisted verification and does not estimate corpus-wide accuracy.

\section{Chapter Results}
\label{app:chapters}
Table~\ref{tab:chapters} lists per-chapter counts and recall for the
primary original-verse condition. Retrieval recall ranges from 14.93\%
(chapter 13) to 40.54\% (chapter 4). DP and Vecalign give identical recall
in 11 chapters, and Vecalign is higher in the other seven. In chapter 8,
the 30 consecutive verses 8.117--8.146 are unmapped because their English
targets are missing from the OCR index, consistent with the missing scan
pages. DP's chapter 8 errors fall at both edges of this gap (8.111--8.116
and 8.147--8.149).

\begin{table}[t]
\centering\small
\begin{tabular}{rrrrrr}
\toprule
Ch. & Source & Mapped & Retr. & DP & Vecalign \\
\midrule
1 & 275 & 273 & 35.16 & 98.17 & 98.17 \\
2 & 375 & 374 & 31.55 & 98.93 & 98.93 \\
3 & 276 & 249 & 27.71 & 98.80 & 99.20 \\
4 & 225 & 222 & 40.54 & 99.55 & 99.55 \\
5 & 180 & 178 & 36.52 & 99.44 & 99.44 \\
6 & 497 & 493 & 19.88 & 99.39 & 99.59 \\
7 & 210 & 205 & 27.32 & 98.05 & 98.05 \\
8 & 271 & 233 & 23.18 & 95.71 & 96.57 \\
9 & 535 & 530 & 27.74 & 98.87 & 99.06 \\
10 & 335 & 307 & 34.20 & 93.49 & 94.14 \\
11 & 708 & 698 & 19.05 & 98.42 & 98.71 \\
12 & 247 & 241 & 27.39 & 92.12 & 92.12 \\
13 & 1170 & 1159 & 14.93 & 98.71 & 98.71 \\
14 & 415 & 411 & 21.17 & 97.81 & 97.81 \\
15 & 599 & 565 & 17.17 & 96.81 & 98.23 \\
16 & 473 & 470 & 18.72 & 96.81 & 96.81 \\
17 & 433 & 430 & 18.84 & 99.07 & 99.07 \\
18 & 1810 & 1786 & 16.29 & 98.32 & 98.32
\\
\bottomrule
\end{tabular}
\caption{Source and mapped counts, and occurrence-aware mapped-verse
recall (\%) for original-verse retrieval, global DP, and restricted Vecalign.}
\label{tab:chapters}
\end{table}

\section{Source and Experiment Provenance}
\label{app:provenance}

\paragraph{Source repairs and translation generation.}
We initially generated translations with DeepSeek-V3.1 671B, GPT-OSS 120B,
and Qwen3.5 397B, served through Ollama's cloud service. The reported
experiments use GPT-OSS.
The saved prompts request English translations preserving meaning,
names, and verse identifiers,
and JSON output without added commentary. Source-content inspection repaired
56 explanation associations, including explanations placed before their verse
in the scrape. Existing translations are reused only when their original
Marathi input matches exactly. Ten newly associated explanations were
translated again. For source 7.174, no matching explanation was recovered,
so the explanation-based conditions use its original verse as a fallback,
with a newly generated English translation. The DeepSeek and Qwen aliases were unavailable during the correction run.
The eleven repair translations use GPT-OSS at temperature zero with the
saved prompt, without English references.
The vector caches include query hashes and model identifiers.

Instruction-prefixed queries use Qwen's \texttt{Instruct:}/\texttt{Query:}
format with the task \emph{Given a Marathi verse, retrieve the English
passage that translates it}. Target vectors are unchanged.

\paragraph{LaBSE encoder.}
We use \texttt{sentence-transformers/LaBSE} at revision
\texttt{836121a0}, with its standard pooling, dense and normalization
modules, batch size 32 and maximum input length 256 tokens. The model
revision and weight hashes are stored with the encoder comparison.
Vectors were computed locally. The Bertalign source and search settings
are shared with the Qwen comparison.

\paragraph{Computing environment.}
On an Apple M2 Pro with 16 GiB RAM, Python 3.11.5 and NumPy 2.4.6,
the saved-vector raw-verse runner took about 19 seconds for all chapters:
top-$k$ retrieval ($k=1,3,5$), greedy variants, four DP gap settings,
and Vecalign. Translation and embedding generation are excluded.

\paragraph{Bertalign implementation.}
We use commit \texttt{df8c63f5} with one-to-one matches and skips.
Length penalties use UTF-8 byte counts. The cosine-only control disables
the margin and length terms.

\section{Additional Diagnostics}
\label{app:diagnostics}

\paragraph{Interpreting forward-search failures.}
A trace using translated-explanation queries shows how a single accepted jump
propagates (Table~\ref{tab:cursor}). Source 2.44 selects English 2.49 at
cosine 0.453, just above the 0.45 threshold, advancing the cursor beyond
English 2.45--2.48. Subsequent abstention leaves the cursor in place and
cannot recover those targets. The next accepted match, for source 2.47,
jumps again to English 2.54. DP recovers the manual links in this interval.

\begin{table}[t]
\centering\small
\setlength{\tabcolsep}{3pt}
\begin{tabular}{rrrrc}
\toprule
Source & Manual & Greedy & Score & Available? \\
\midrule
2.43 & 43 & 43 & 0.817 & Yes \\
2.44 & 44 & 49 & 0.453 & Yes \\
2.45 & 45 & -- & 0.429 & No \\
2.46 & 46 & -- & 0.408 & No \\
2.47 & 47 & 54 & 0.633 & No \\
\bottomrule
\end{tabular}
\caption{Greedy search with translated-explanation queries and without
number preference in chapter 2. Score is
the best candidate cosine, including rejected candidates. Availability
indicates whether the manual target remains in the search window.}
\label{tab:cursor}
\end{table}

\paragraph{Paired manual and heuristic references.}
The larger paired-reference population contains 1,675 identity-region and
5,024 divergence-region verses with both references and a GPT-OSS hypothesis.
With identical hypotheses and the chrF settings in Section~\ref{sec:utility},
substituting the heuristic references lowers divergence-region chrF by
11.29 points. The identity-region difference is one point.

\begin{table}[t]
\centering\small
\begin{tabular}{lrr}
\toprule
Region & Manual & Heuristic \\
\midrule
Identity & 32.99 & 31.99 \\
Divergence & 32.91 & 21.62 \\
\bottomrule
\end{tabular}
\caption{chrF for identical GPT-OSS hypotheses scored against manual and
heuristic-aligner references. The paired population is fixed within each region.}
\label{tab:chrf}
\end{table}

The common four-reference comparison in Table~\ref{tab:strong_chrf} excludes
30 of these cases because a strong-aligner reference is unavailable.
Its conclusions compare all reference types on identical hypotheses and
records.

\end{document}